\documentclass[10pt,twocolumn,letterpaper]{article}

\usepackage[pagenumbers]{cvpr}

\usepackage{tcolorbox}
\tcbuselibrary{breakable,skins}
\newcounter{suppprotocol}
\renewcommand{\thesuppprotocol}{\arabic{suppprotocol}}
\newtcolorbox{suppprotocol}[1]{enhanced,
colback=black!2,colframe=black!35,colbacktitle=black!35,
coltitle=white,fonttitle=\normalfont\bfseries,
fontupper=\normalfont\small,boxrule=0.4pt,arc=2mm,
left=7pt,right=7pt,top=6pt,bottom=6pt,
toptitle=3pt,bottomtitle=3pt,title={#1},
before upper={\raggedright},before skip=6pt,after skip=6pt}
\usepackage{algorithm}
\usepackage{algpseudocode}
\definecolor{projk}{rgb}{0.58, 0, 0.827}

\definecolor{cvprblue}{rgb}{0.21,0.49,0.74}
\usepackage[pagebackref,breaklinks,colorlinks,allcolors=cvprblue]{hyperref}

\usepackage{titletoc}
\usepackage{booktabs,tabularx,array,colortbl}

\def\confName{CVPR}
\def\confYear{2027}

\title{\emph{One Change at a Time}: Compositional Text-to-Image Generation\\via Counterfactual Interventions}

\author{
Mingkun Chang$^{1}$,\,\, %
Zhuofu Li$^{1}$,\,\, %
Chengzhuo Tong$^{2}$,\,\, %
Bohan Zeng$^{2}$ \\%
Yancheng Li$^{3}$,\,\, %
Jichang Li$^{1}$,\,\, %
Guanbin Li$^{1,4,\dagger}$ \\ %
{$^{1}$Sun Yat-sen University \,\, %
$^{2}$Peking University \,\, %
$^{3}$Xidian University} \,\, %
{$^{4}$Shenzhen Loop Area Institute} \\ %
}

\makeatletter
\apptocmd{\@maketitle}{%
    \begingroup
    \centering
    \vspace{-20pt}
    \includegraphics[width=0.99\textwidth]{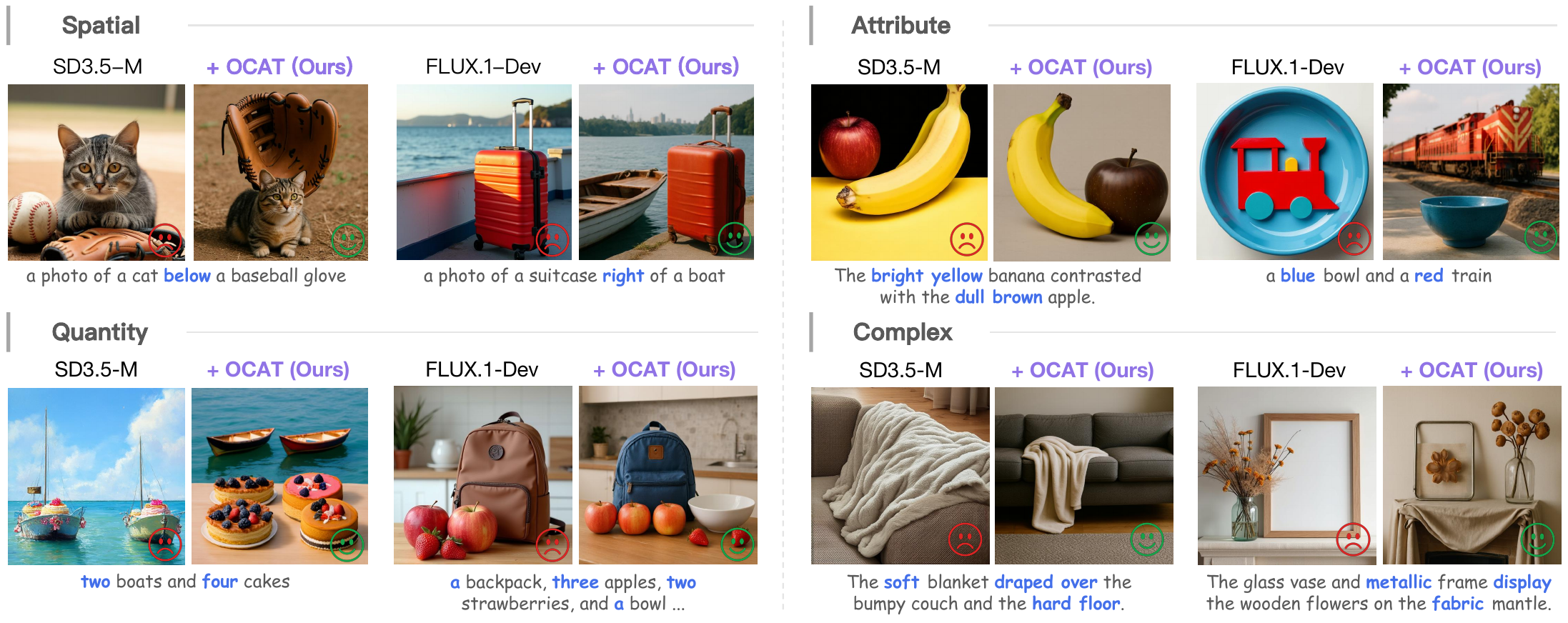}
    \vspace{-4pt}
    \captionsetup{belowskip=10pt}
    \captionof{figure}{\textbf{OCAT enables faithful compositional text-to-image generation.} Base models (SD3.5-M and FLUX.1-Dev) struggle to satisfy fine-grained prompt constraints, exhibiting \emph{spatial misalignments}, \emph{attribute misbindings}, \emph{counting errors}, and \emph{complex multi-constraint failures}. OCAT mitigates these limitations through single-factor counterfactual interventions and structured assignment supervision.}
    \label{fig:teaser}
    \par
    \endgroup
}{}{}
\makeatother

\begin{document}
\maketitle

\begingroup
\renewcommand{\thefootnote}{}
\footnotetext{
$^\dagger$Corresponding Author
}
\endgroup

\begin{abstract}
Modern flow matching models achieve remarkable visual fidelity in text-to-image (T2I) generation, yet compositional generation remains a persistent challenge.
Comparative supervision has recently emerged as a promising direction, contrasting images across alternative captions or visual variants to enforce faithful factor binding.
However, existing comparative supervision often remains confounded, as paired variants typically entangle target factors with unintended semantic or visual shifts.
To bridge the gap, we propose \textbf{OCAT}, framing compositional learning as single-factor counterfactual interventions under invariant scene contexts.
To curate such controlled interventions at scale, we build a 3D simulation pipeline with agent-guided repair, producing \textbf{OCAT-Instruct-24K} with isolated factor variations across canonical composition types.
To exploit such variations, we design a counterfactual assignment objective for flow matching that discriminates target factors while maintaining flow regression and generation fidelity.
Results on GenEval and T2I-CompBench++ across SD3.5 Medium and FLUX.1-Dev demonstrate consistent compositional gains, notably in spatial relations and attribute binding.
Collectively, our findings highlight the value of scene context invariance, demonstrating the promise of controlled counterfactual supervision for T2I generation.
\end{abstract}

\section{Introduction}

Text-to-image (T2I) generation has advanced remarkably in recent years, enabling high-fidelity visual synthesis~\cite{dit,sdxl,janus-pro,bagel,gpt4o,nano-banana,cof-t2i,sensenova}.
Among modern generative paradigms, flow matching~\cite{flow-match,flow2-building-normalizing-flows-stochastic,flow1-straight-fast-learning} has been widely adopted by leading T2I models~\cite{sd3,flux1-dev,qwen-image,z-image}.
Despite these advances, \textbf{compositional generation} remains a persistent challenge~\cite{survey1,survey2,conceptmix,spatialgeneval}, where models struggle to faithfully follow fine-grained constraints by correctly composing factors such as \emph{spatial relations}, \emph{attributes}, \emph{quantities} and \emph{interactions} specified in a prompt~\cite{geneval,t2icompbench,t2icompbench++}.

To better satisfy such constraints, recent efforts broadly fall into two categories: inference-time guidance via attention or trajectory steering~\cite{makeitcount,cdg,taca,promptreinjection}, and training-time supervision via auxiliary objectives or preference tuning~\cite{itercomp,t2i-r1,flow-grpo,cmo}.
Within the latter direction, contrastive and preference-based methods leverage paired comparisons to improve prompt adherence~\cite{softrepa,evogen,bidpo,focusdiff,agentcomp,agsm}, typically by evaluating images against mismatched captions or comparing them with synthesized or edited variants.
These efforts highlight the potential of comparative supervision in compositional learning.
However, such comparisons do not necessarily isolate the target compositional factor, as mismatched captions lack controlled visual counterparts, while image variants from generative or editing models can easily introduce unintended visual shifts, such as background changes or viewpoint drift, entangling target factors with scene variations.
Consequently, systematic harnessing of strictly controlled comparisons remains \textbf{underexplored}, limited by both the scarcity of such data in natural corpora and the difficulty of constructing them cleanly at scale.

To fill the gap, we introduce \textbf{OCAT} (\underline{\textbf{O}}ne \underline{\textbf{C}}hange \underline{\textbf{a}}t a \underline{\textbf{T}}ime), a framework coupling programmatic data generation with structured training supervision.
At the core of OCAT is constructing \textbf{counterfactual groups} via \textbf{interventions}: scene variables such as background, lighting, and camera pose remain invariant, while intervening on exactly one target factor at a time (\emph{e.g.}, placing object $A$ to the \emph{left} or \emph{right} of object $B$), thereby isolating compositional transitions from spurious visual correlations.
To implement such surgical interventions without relying on neural editing models, OCAT employs a \textbf{3D simulation pipeline} built on the 3D graphics engine Blender~\cite{blender}.
By decoupling assets into three functional roles (foreground objects, support surfaces, and backgrounds), the pipeline jointly constructs paired scenes that enforce context invariance while satisfying spatial feasibility constraints, such as surface contact, collision avoidance, and camera visibility.
Furthermore, an agent-guided repair loop adjusts failing configurations and recovers valid samples without lowering validation standards.
This yields \textbf{OCAT-Instruct-24K}, a curated dataset comprising 24K-scale counterfactual groups across six canonical intervention types, including horizontal, vertical, depth, size, color and count.

While counterfactual groups isolate targeted factor shifts, standard flow matching optimizes each image-text pair independently. To exploit this within-group structure, OCAT introduces \textbf{counterfactual assignment training}.
Under a shared noise latent, velocity errors are computed on both matched and swapped image-caption pairs, framing factor alignment as a bijective assignment problem.
To enforce factor discrimination while retaining matched flow regression, we apply a ranking penalty between matched and swapped assignments with a stop-gradient on the matched residual.
To further preserve generative fidelity and mitigate rendering-domain shift, after a general-domain warm-up, the optimization is jointly regularized with a parallel general-domain image stream under standard flow matching.
By coupling controlled scene invariance with structured assignment supervision, OCAT offers a principled framework to improve compositional generation.

Extensive experiments across backbones and parameter scales validate the effectiveness.
Integrating OCAT into Stable Diffusion 3.5 Medium~\cite{sd3} (SD3.5-M) and FLUX.1-Dev~\cite{flux1-dev} yields substantial gains on GenEval~\cite{geneval} and T2I-CompBench++~\cite{t2icompbench++}.
Our ablations further reveal \textbf{three key findings}: (1) \emph{scene context invariance improves compositional adherence over recombined or context-varying supervision}; (2) \emph{assignment ranking and matched flow regression are complementary, with stop-gradient improving their joint optimization}; and (3) \emph{general-domain regularization preserves generation fidelity during counterfactual training}.
We provide qualitative comparisons in Figure~\ref{fig:teaser}.

Our core contributions are summarized as follows:
\begin{itemize}[leftmargin=*,itemsep=1pt,topsep=2pt]
    \item \textbf{Framework.} We propose \emph{OCAT}, a framework to investigate compositional T2I generation through single-factor counterfactual interventions under fixed scene contexts.

    \item \textbf{Data curation.} We build a 3D simulation pipeline with agent-guided repair to ensure scene invariance, curating \emph{OCAT-Instruct-24K} for clean counterfactual supervision.

    \item \textbf{Training.} We design a counterfactual assignment objective to enforce compositional factor discrimination while maintaining flow regression and generation fidelity.

    \item \textbf{Validation.} Our experiments show consistent compositional gains on challenging benchmarks, while ablations confirm the additional benefits of scene context invariance and structured assignment beyond pure data scaling.
\end{itemize}

\section{Related Work}
\label{sec:related_work}

\noindent\textbf{Compositional text-to-image generation.}
Prior work improves compositional adherence via inference-time guidance and training-time supervision.
Inference-time methods intervene during sampling via attention modulation~\cite{attention,taca}, prompt reinjection~\cite{promptreinjection}, denoising trajectory correction~\cite{makeitcount,focus,cdg}, or test-time search~\cite{scaling-inference}.
Training-time methods instead optimize generators through concept grounding, attention alignment, and spatial data curation~\cite{vsc,ctcal,compass,spright}, or via reward-based post-training~\cite{t2i-r1,itercomp,flow-grpo,cmo,spatial-reward}.
Building on the training-time paradigm, OCAT moves beyond isolated single-prompt supervision to train generators across controlled compositional variations.

\begin{figure*}[t]
\centering
\includegraphics[width=0.99\linewidth]{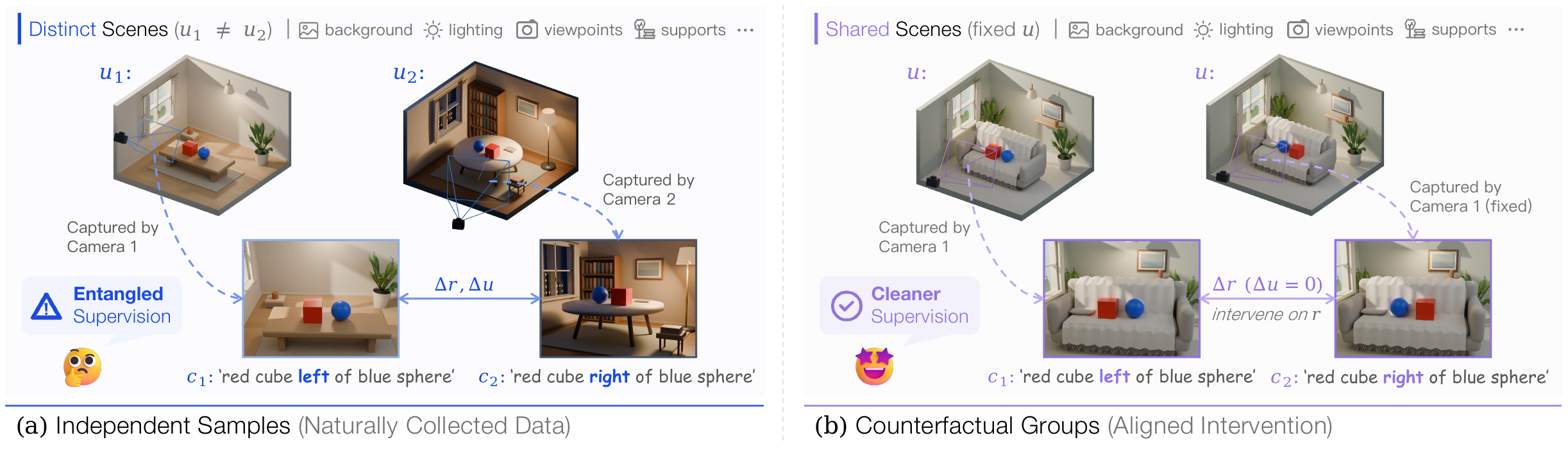}
\vspace{-6pt}
\caption{\textbf{Comparison of supervision paradigms.} \textbf{(a)} \emph{Naturally collected data} confounds compositional changes with uncontrolled scene variations ($\Delta u \neq 0$). \textbf{(b)} \emph{Counterfactual groups} isolate target interventions ($\Delta r$) by holding the shared scene context fixed ($\Delta u = 0$).}
\vspace{-10pt}
\label{fig:motivation}
\end{figure*}

\noindent\textbf{Comparative and counterfactual supervision.}
Recent works leverage paired comparisons to sharpen compositional alignment. One line contrasts matched and mismatched text conditions to extract alignment signals from denoising or score-matching objectives~\cite{softrepa,agsm}. Another builds visual contrasts via generative image synthesis, editing, and filtering for contrastive, preference, or reinforcement learning~\cite{evogen,bidpo,focusdiff,agentcomp}. While effective, caption-level contrasts lack paired visual counterparts, whereas generated or edited images still leave unintended context shifts difficult to rule out despite filtering and iterative refinement. In contrast, OCAT enforces shared scene contexts and single-factor edit scopes directly at the 3D scene-parameter level, jointly validating all rendered group states to provide controlled counterfactual supervision.
\section{Methodology}

We introduce \textbf{OCAT} (\underline{\textbf{O}}ne \underline{\textbf{C}}hange \underline{\textbf{a}}t a \underline{\textbf{T}}ime), a framework that harnesses single-factor counterfactual interventions under invariant scene contexts for compositional text-to-image generation. 
We first formalize the motivation for counterfactual groups (\S\ref{sec:preliminaries}), then detail the 3D simulation pipeline and \textbf{OCAT-Instruct-24K} dataset (\S\ref{sec:data}), and finally present the counterfactual assignment objective (\S\ref{sec:training}).

\subsection{Preliminaries and Motivation}
\label{sec:preliminaries}

\noindent\textbf{Rectified flow.} We build upon latent text-to-image generative models trained with rectified flow~\cite{sd3,flux1-dev,flow1-straight-fast-learning,flow2-building-normalizing-flows-stochastic}.
Let $x_1$ denote the clean image latent paired with a text caption $c$, and $x_0\sim\mathcal{N}(0,\mathbf{I})$ the initial Gaussian noise. Rectified Flow constructs a linear interpolation trajectory $x_t=(1-t)x_0+t x_1$, where $t\in[0,1]$, and learns a conditional velocity field $v_\theta(x_t,t,c)$ by minimizing:
\begin{equation}
\mathcal{L}_{\mathrm{FM}}
=
\mathbb{E}_{x_1,c,x_0,t}
\left[
\left\|
v_\theta(x_t,t,c)-(x_1-x_0)
\right\|_2^2
\right].
\end{equation}

\noindent\textbf{Motivation.}
Standard flow matching typically trains on independent image-text pairs without explicit cross-sample comparisons. Intuitively, contrasting paired samples that differ in a single compositional factor under an invariant scene context can offer clearer supervision for compositional alignment. However, natural corpora rarely exhibit such structure: as shown in Figure~\ref{fig:motivation}(a), images depicting different relations often also vary in support surfaces, backgrounds, viewpoints, and lighting, confounding target shifts with uncontrolled scene variations.

\noindent\textbf{Counterfactual groups.} We thus introduce an aligned data structure: two samples share identical scene variables, and their compositional configurations differ only along the fields targeted by the intervention (Figure~\ref{fig:motivation}(b)).
For each group member $i\in\{1,2\}$, let $u_i$ denote the scene variables and $r_i$ the compositional factor configuration.
With $u_1=u_2=u$, the paired observations are:
\begin{equation}
\begin{aligned}
(x_1^{(1)},c_1) &= \bigl(x_1(u,r_1),c(u,r_1)\bigr), \\
(x_1^{(2)},c_2) &= \bigl(x_1(u,r_2),c(u,r_2)\bigr).
\end{aligned}
\end{equation}
Holding $u$ fixed isolates the visual effect of the change in compositional configuration, providing a cleaner supervision signal for compositional generation.

\subsection{Counterfactual Data Curation}
\label{sec:data}

\begin{figure*}[t]
\centering
\includegraphics[width=0.99\linewidth]{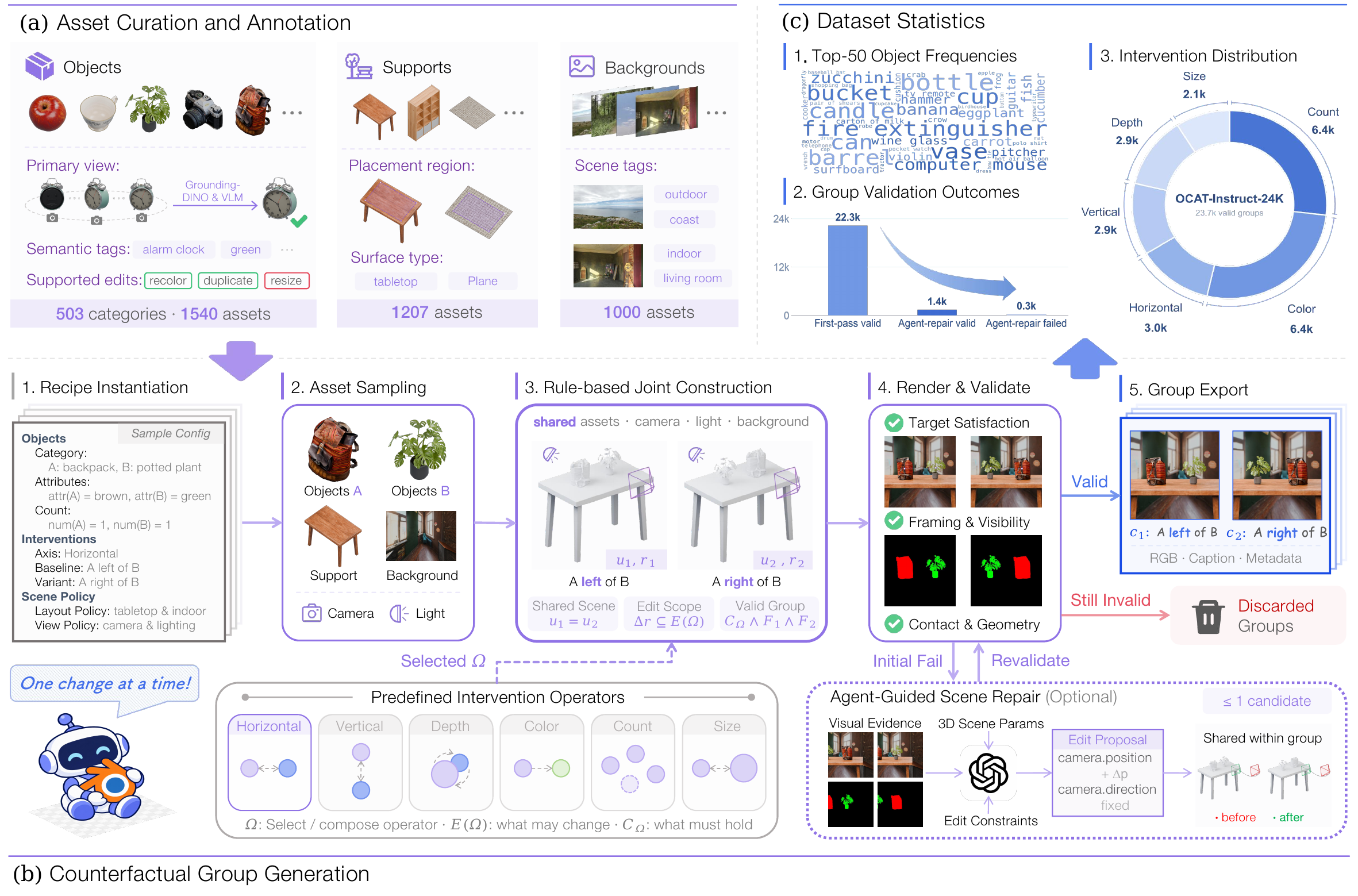}
\vspace{-6pt}
\caption{\textbf{Counterfactual data curation.} 
\textbf{(a)} \emph{Asset curation and annotation}: we curate decoupled asset libraries for counterfactual scene rendering. 
\textbf{(b)} \emph{Counterfactual group generation}: a simulation pipeline executes intervention operators under fixed scene variables, with an agent-guided repair loop to recover invalid candidates. 
\textbf{(c)} \emph{Dataset statistics}: summary of the resulting \textbf{OCAT-Instruct-24K} dataset.}
\vspace{-10pt}
\label{fig:data}
\end{figure*}

Although generative or editing models offer an alternative to manual collection, they can easily introduce confounding shifts to non-target attributes~\cite{evogen,agentcomp,focusdiff}. 
We instead adopt a {3D simulation pipeline} that enables precise control over targeted factor interventions while keeping scene context invariant. 
As shown in Figure~\ref{fig:data}, the pipeline comprises two primary stages: asset curation and annotation (\S\ref{sec:asset}) and counterfactual group generation (\S\ref{sec:generation}). The resulting dataset is detailed in \S\ref{sec:dataset_statistics}.

\subsubsection{Asset Curation and Annotation}
\label{sec:asset}

Generating controlled counterfactual groups demands isolating targeted factor interventions from their underlying physical supports and global visual context. We therefore decouple our asset library into three functional roles with distinct operational granularities: \emph{foreground objects} defining compositional factors through their attributes and poses, \emph{support surfaces} providing feasible placement regions, and \emph{backgrounds} establishing coherent visual context.

We collect assets from public repositories\footnote{Asset sources and licenses are detailed in Appendix~\ref{app:data}.}, curating 1,540 foreground objects across 503 categories, 1,207 support surfaces, and 1,000 backgrounds. For foreground objects, we determine canonical viewing angles by rendering multiview projections validated jointly by GroundingDINO~\cite{groundingdino} and Qwen3-VL-8B~\cite{qwen3-vl}. From the primary view, we infer missing semantic tags (\textit{e.g.}, category, color, and shape) via Qwen3-VL-8B, and verify editability by programmatically executing operations such as recoloring, duplication, and resizing. For support surfaces, we annotate surface types and mark feasible placement regions. For backgrounds, we assign contextual scene tags such as indoor and coastal environments.

\subsubsection{Counterfactual Group Generation}
\label{sec:generation}

\noindent\textbf{Recipe instantiation and sampling.} 
Each group is instantiated from a structured recipe that specifies: (1) \textit{object roles} defining participating categories, instance counts, and attributes; (2) an \textit{intervention specification} denoting the target factor to modify with its baseline and variant states; and (3) a \textit{scene policy} governing asset compatibility as well as camera and lighting. Following this recipe, we sample compatible objects, a support surface, and a background from the annotated library, and generate shared camera and lighting parameters according to the scene policy.
Meanwhile, we derive paired captions by filling a shared prompt template with the invariant scene context and the respective baseline and variant states, ensuring that the textual edit is strictly confined to the targeted intervention.

\begin{figure*}[t]
\centering
\includegraphics[width=0.99\linewidth]{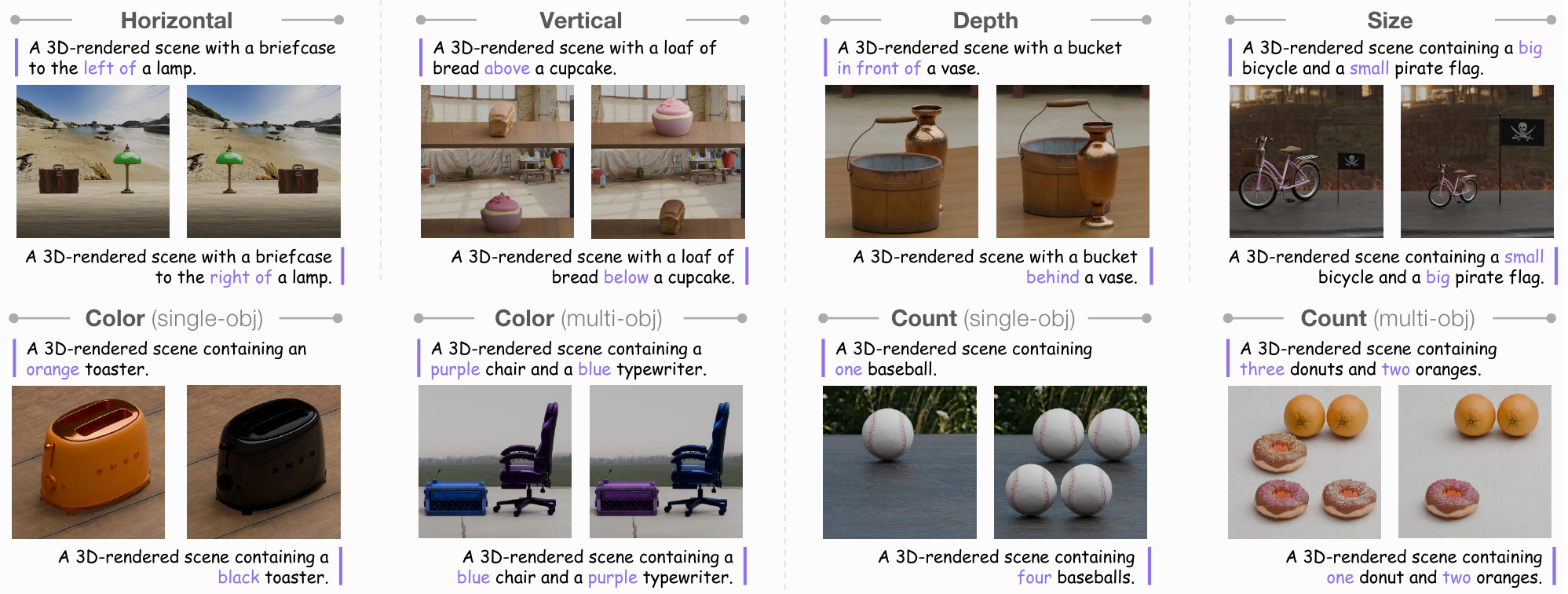}
\vspace{-4pt}
\caption{\textbf{OCAT-Instruct-24K dataset overview.} We illustrate representative examples across six intervention types, covering \emph{horizontal}, \emph{vertical}, \emph{depth}, \emph{size}, \emph{color}, and \emph{count}. Each counterfactual group pairs two rendered images with their corresponding prompts.}
\vspace{-10pt}
\label{fig:dataset}
\end{figure*}

\noindent\textbf{Joint construction.} We jointly construct both group members within the 3D graphics engine Blender~\cite{blender} under operator-defined constraints. We represent each member $i$ by $(u_i, r_i)$, where $u_i$ encapsulates shared scene variables (\textit{e.g.}, camera pose, lighting, support, and background) and $r_i$ denotes compositional factor states. The recipe determines the intervention operator $\Omega$, which specifies an edit scope $E(\Omega)$ restricting variable factor fields and target constraints $C_\Omega$ enforcing baseline and variant states. Joint construction seeks a configuration pair satisfying
\begin{equation}
    u_1 = u_2,
    \qquad \Delta r \subseteq E(\Omega),
    \qquad C_\Omega \land F_1 \land F_2,
\end{equation}
where $\Delta r := \{k \mid r_{1,k} \neq r_{2,k}\}$ denotes the set of changed factor fields (allowing coordinated multi-object edits along one compositional dimension), and $F_i$ is the feasibility predicate for member $i$, ensuring valid surface contact, collision avoidance, framing, and visibility requirements.

\noindent\textbf{Group validation.} To ensure that the constructed pair satisfies both intervention constraints and camera-view presentation requirements, we render both members and evaluate three criteria: (1) \textit{target satisfaction} via operator-specific checks to confirm the intended factor change; (2) \textit{framing and visibility} using projected geometry and instance masks to prevent frame clipping or severe occlusions; and (3) \textit{contact and geometry} through mesh checks to ensure valid surface contact and collision-free placement. A group is accepted only when both members pass all checks; candidates that fail any check are routed to agent-guided repair.

\noindent\textbf{Agent-guided repair.} 
To recover failing candidates without relaxing acceptance standards, we deploy a {multimodal agent} to refine scene configurations. Conditioned on the rendered evidence, 3D scene parameters, validation feedback, and edit constraints, the agent proposes targeted parameter updates (\textit{e.g.}, camera repositioning, object translation, or scaling) while preserving the prescribed intervention $\Omega$. Shared scene parameters are updated synchronously across both members, whereas object-level adjustments remain strictly within the permitted repair scope. Both members are then re-rendered and subject to identical validation.  To balance throughput against computational cost, we evaluate at most one repair candidate per group, exporting accepted groups and discarding unresolvable ones.

\subsubsection{Dataset Statistics}
\label{sec:dataset_statistics}
We construct \textbf{OCAT-Instruct-24K}, a dataset comprising approximately 23.7k valid counterfactual groups and 47.4k images across six intervention types: count, color, horizontal, vertical, depth, and size. Of the 24k candidate groups, 22.3k (92.9\%) pass initial validation. Agent-guided repair recovers 1.4k of the remaining 1.7k groups (82.4\%), bringing the overall acceptance rate to 98.8\%. A further 0.3k groups remain invalid and are discarded.

We provide visualizations of each intervention type in Figure~\ref{fig:dataset}, and further details of the data construction process and typical cases of agent-guided repair in Appendix~\ref{app:data}.

\subsection{Counterfactual Assignment Training}
\label{sec:training}

\begin{table*}[t]
\caption{\textbf{Performance on GenEval.} The best and second-best \emph{Overall} scores are in \textbf{bold} and \underline{underlined}, respectively.}
\vspace{-4pt}
\label{tab:geneval}
\centering\small\setlength{\tabcolsep}{3pt}\renewcommand{\arraystretch}{1.12}
\begin{tabularx}{\textwidth}{l*{7}{>{\centering\arraybackslash}X}}
\toprule
\textbf{Model} & \textbf{Single obj.} & \textbf{Two obj.} & \textbf{Count.} & \textbf{Colors} & \textbf{Position} & \textbf{Color attr.} & \textbf{Overall} \\
\midrule
SDXL~\cite{sdxl} & 0.98 & 0.74 & 0.39 & 0.85 & 0.15 & 0.23 & 0.55 \\
DALL-E~3~\cite{dalle3} & 0.96 & 0.87 & 0.47 & 0.83 & 0.43 & 0.45 & 0.67 \\
Janus-Pro-7B~\cite{janus-pro} & 0.99 & 0.89 & 0.59 & 0.90 & 0.79 & 0.66 & 0.80 \\
SD3.5-Large~\cite{sd3} & 1.00 & 0.92 & 0.71 & 0.84 & 0.26 & 0.60 & 0.72 \\
Infinity-8B~\cite{infinity} & 1.00 & 0.94 & 0.78 & 0.89 & 0.58 & 0.77 & 0.82 \\
T2I-R1~\cite{t2i-r1} & 0.99 & 0.89 & 0.51 & 0.92 & 0.77 & 0.67 & 0.79 \\
FocusDiff-7B~\cite{focusdiff} & 0.98 & 0.93 & 0.65 & 0.91 & 0.90 & 0.77 & 0.86 \\
\midrule
SD3.5-M~\cite{sd3} & 0.99 & 0.87 & 0.57 & 0.82 & 0.26 & 0.60 & 0.68 \\
\rowcolor[rgb]{0.93333,0.92549,0.94902} \quad \textbf{+ OCAT (Ours)} & 0.99 & 0.94 & 0.82 & 0.91 & 0.87 & 0.79 & \textbf{0.89} \\
FLUX.1-Dev~\cite{flux1-dev} & 0.99 & 0.80 & 0.73 & 0.77 & 0.20 & 0.46 & 0.66 \\
\rowcolor[rgb]{0.93333,0.92549,0.94902} \quad \textbf{+ OCAT (Ours)} & 0.99 & 0.94 & 0.88 & 0.89 & 0.84 & 0.66 & \underline{0.87} \\
\bottomrule
\end{tabularx}
\vspace{-4pt}
\end{table*}
\begin{table*}[t]
\caption{\textbf{Performance on T2I-CompBench++.} The best and second-best \emph{Average} scores are in \textbf{bold} and \underline{underlined}, respectively. 
}
\vspace{-4pt}
\label{tab:compbench}
\centering\small\setlength{\tabcolsep}{2.5pt}\renewcommand{\arraystretch}{1.12}
\begin{tabularx}{\textwidth}{@{}l*{8}{>{\centering\arraybackslash}X}@{}}
\toprule
\textbf{Model} & \textbf{Color} & \textbf{Shape} & \textbf{Texture} & \textbf{2D Spatial} & \textbf{3D Spatial} & \textbf{Non-spatial} & \textbf{Numeracy} & \textbf{Average} \\
\midrule
SDXL~\cite{sdxl} & 0.5879 & 0.4687 & 0.5299 & 0.2133 & 0.3566 & 0.3119 & 0.4991 & 0.4239 \\
DALL-E~3~\cite{dalle3} & 0.7785 & 0.6205 & 0.7036 & 0.2865 & 0.3744 & 0.3003 & 0.5926 & 0.5223 \\
Janus-Pro-7B~\cite{janus-pro} & 0.5145 & 0.3323 & 0.4069 & 0.1566 & 0.2753 & 0.3137 & 0.4406 & 0.3486 \\
SD3.5-Large~\cite{sd3} & 0.7809 & 0.6084 & 0.7296 & 0.2894 & 0.3858 & 0.3179 & 0.6368 & 0.5355 \\
Infinity-8B~\cite{infinity} & 0.8270 & 0.6040 & 0.7530 & 0.3650 & 0.4140 & 0.3160 & 0.6120 & 0.5559 \\
T2I-R1~\cite{t2i-r1} & 0.8289 & 0.5961 & 0.7365 & 0.3395 & 0.3894 & 0.3097 & 0.6135 & 0.5448 \\
FocusDiff-7B~\cite{focusdiff} & 0.8170 & 0.5969 & 0.7212 & 0.4530 & 0.3964 & 0.3156 & 0.6029 & 0.5576 \\
\midrule
SD3.5-M~\cite{sd3} & 0.7984 & 0.5625 & 0.7324 & 0.2945 & 0.3774 & 0.3145 & 0.5878 & 0.5239 \\
\rowcolor[rgb]{0.93333,0.92549,0.94902} \quad + \textbf{OCAT (Ours)} & 0.8522 & 0.6038 & 0.7398 & 0.4925 & 0.4461 & 0.3192 & 0.7085 & \textbf{0.5946} \\
FLUX.1-Dev~\cite{flux1-dev} & 0.7441 & 0.4789 & 0.6003 & 0.2606 & 0.3912 & 0.3072 & 0.6147 & 0.4853 \\
\rowcolor[rgb]{0.93333,0.92549,0.94902} \quad + \textbf{OCAT (Ours)} & 0.8505 & 0.5768 & 0.6981 & 0.4461 & 0.4141 & 0.3129 & 0.7114 & \underline{0.5728} \\
\bottomrule
\end{tabularx}
\vspace{-8pt}
\end{table*}

Standard flow matching separately optimizes conditional velocity fields over independent image-text pairs without exploiting within-group structure. We introduce counterfactual assignment training to isolate compositional changes within each group while maintaining generation fidelity.

\noindent\textbf{Counterfactual objective.}
Within each counterfactual group, the paired images $\{x_1^{(1)}, x_1^{(2)}\}$ and captions $\{c_1, c_2\}$ form two bijective assignments: matched and swapped. Since both samples share the scene context $u$, these assignments differ strictly in the correspondence of the intervened factor $r$. Correct identification of the intervened factor $r$ implies a lower velocity prediction error for the matched assignment relative to the swapped one.

To optimize the model toward correct factor-text alignments, we construct interpolated trajectories $x_t^{(i)} = (1-t)x_0 + t x_1^{(i)}$ using a shared noise $x_0 \sim \mathcal{N}(0, \mathbf{I})$ and timestep $t \in [0, 1]$ for both images, and compute the velocity prediction error for each image-caption pair in the group:
\begin{equation}
e_{ij} = \left\| v_\theta(x_t^{(i)}, t, c_j) - (x_1^{(i)} - x_0) \right\|_2^2.
\end{equation}
The mean errors for the matched and swapped assignments are then defined as $E_{\mathrm{m}} = (e_{11} + e_{22}) / 2$ and $E_{\mathrm{s}} = (e_{12} + e_{21}) / 2$, respectively.
Treating the temperature-scaled negative errors $-E_{\mathrm{m}}/\tau$ and $-E_{\mathrm{s}}/\tau$ as assignment logits, the binary cross-entropy objective for selecting the matched assignment simplifies to $\operatorname{softplus}((E_{\mathrm{m}} - E_{\mathrm{s}}) / \tau)$.
Since pairwise ranking only constrains relative error differences without bounding the matched regression error, we retain $E_{\mathrm{m}}$ explicitly and add the softplus penalty scaled by $\lambda\tau$. To prevent the ranking term from reweighting the flow-matching gradients of matched pairs, we apply a stop-gradient (sg) to $E_{\mathrm{m}}$ inside the penalty, yielding the counterfactual loss  $\mathcal{L}_{\mathrm{CF}}$:
\begin{equation}
\mathcal{L}_{\mathrm{CF}}
= E_{\mathrm{m}}
+ \lambda\tau\,\operatorname{softplus}\!\left(
\frac{\operatorname{sg}(E_{\mathrm{m}})-E_{\mathrm{s}}}{\tau}
\right).
\end{equation}

\noindent\textbf{General-domain regularization.}
Training exclusively on synthesized counterfactual data risks biasing the velocity field toward domain-specific rendering characteristics (\emph{e.g.}, idealized materials and illumination). To maintain generation fidelity, we first warm up the model on general-domain image-text pairs. During counterfactual training, we incorporate a parallel general-domain stream into each training step, supervised by the standard flow-matching loss $\mathcal{L}_{\mathrm{FM}}^{\mathrm{gen}}$.

By combining within-group assignment discrimination with regularizing flow matching on general-domain images, we define the overall counterfactual assignment loss as:
\begin{equation}
\mathcal{L}_{\mathrm{CA}} = \mathcal{L}_{\mathrm{CF}} + \beta\,\mathcal{L}_{\mathrm{FM}}^{\mathrm{gen}},
\end{equation}
where $\beta$ balances counterfactual factor alignment against general generation fidelity. Further details of the training procedure are provided in Appendix~\ref{app:training}.

\section{Experiments}

\subsection{Experimental Setting}
\label{sec:experimental-setting}

\begin{table*}[t]
\caption{\textbf{Core design ablations on GenEval.}
\textbf{(a)} Training recipes across pretrained and general FM warm-up initializations.
\textbf{(b)} Objective variants with general-domain regularization (AS: assignment; SG: stop-gradient on matched error $E_{\mathrm{m}}$).
\textbf{(c)} Group construction variants: \emph{recombined} pairs samples across different groups; \emph{mixed-context} perturbs scene contexts within groups while keeping other variables fixed.}
\vspace{-4pt}
\label{tab:ablation}
\centering
\small
\setlength{\tabcolsep}{3pt}
\setlength{\heavyrulewidth}{1pt}
\setlength{\lightrulewidth}{0.4pt}
\renewcommand{\arraystretch}{1.16}
\begin{minipage}[t]{\columnwidth}
\vspace{0pt}\textbf{(a) Initialization and training recipe}\par\smallskip
\begin{tabularx}{\linewidth}{>{\raggedright\arraybackslash}Xcccc}
\toprule
\textbf{Training recipe} & \textbf{Overall} & \textbf{Pos.} & \textbf{Count.} & \textbf{Color attr.}\\
\midrule
\multicolumn{5}{@{}l}{\itshape From SD3.5-M base}\\
Base checkpoint & 0.68 & 0.26 & 0.57 & 0.60 \\
General FM & 0.78 & 0.40 & 0.79 & 0.71\\
CF FM & 0.75 & 0.39 & 0.73 & 0.64\\
\rowcolor[rgb]{0.93333,0.92549,0.94902} \textbf{OCAT (Ours)} & \textbf{0.81} & \textbf{0.49} & \textbf{0.82} & \textbf{0.73}\\
\midrule
\multicolumn{5}{@{}l}{\itshape From general warm-up}\\
Warm-up checkpoint & 0.83 & 0.69 & 0.73 & 0.74\\
Continue general FM & 0.85 & 0.73 & 0.75 & 0.77\\
CF FM & 0.84 & 0.79 & 0.74 & 0.75\\
\rowcolor[rgb]{0.93333,0.92549,0.94902} \textbf{OCAT (Ours)} & \textbf{0.89} & \textbf{0.87} & \textbf{0.82} & \textbf{0.79}\\
\bottomrule
\end{tabularx}
\end{minipage}\hfill
\begin{minipage}[t]{\columnwidth}
\vspace{0pt}\noindent\textbf{(b) Counterfactual objective}\par\smallskip
\begin{tabularx}{\linewidth}{>{\raggedright\arraybackslash}Xcccc}
\toprule
\textbf{CF objective} & \textbf{Overall} & \textbf{Pos.} & \textbf{Count.} & \textbf{Color attr.}\\
\midrule
Flat FM & 0.86 & 0.79 & 0.77 & 0.76\\
AS Only & 0.86 & 0.82 & 0.79 & 0.71\\
FM + AS & 0.87 & 0.83 & 0.78 & 0.74\\
\rowcolor[rgb]{0.93333,0.92549,0.94902} \textbf{FM + SG-AS (Ours)} &  \textbf{0.89} & \textbf{0.87} & \textbf{0.82} & \textbf{0.79}\\
\bottomrule
\end{tabularx}
\par\vspace{6pt}
\noindent\textbf{(c) Controlled group construction}\par\smallskip
\noindent\begin{tabularx}{\linewidth}{>{\raggedright\arraybackslash}Xcccc}
\toprule
\textbf{Group type} & \textbf{Overall} & \textbf{Pos.} & \textbf{Count.} & \textbf{Color attr.}\\
\midrule
Recombined & 0.85 & 0.81 & 0.74 & 0.77\\
Mixed-context & 0.86 & 0.83 & 0.78 & 0.77\\
\rowcolor[rgb]{0.93333,0.92549,0.94902} \textbf{Shared-context (Ours)} & \textbf{0.89} & \textbf{0.87} & \textbf{0.82} & \textbf{0.79}\\
\bottomrule
\end{tabularx}
\end{minipage}
\vspace{-8pt}
\end{table*}

\begin{figure}[t]
\centering
\includegraphics[width=\linewidth]{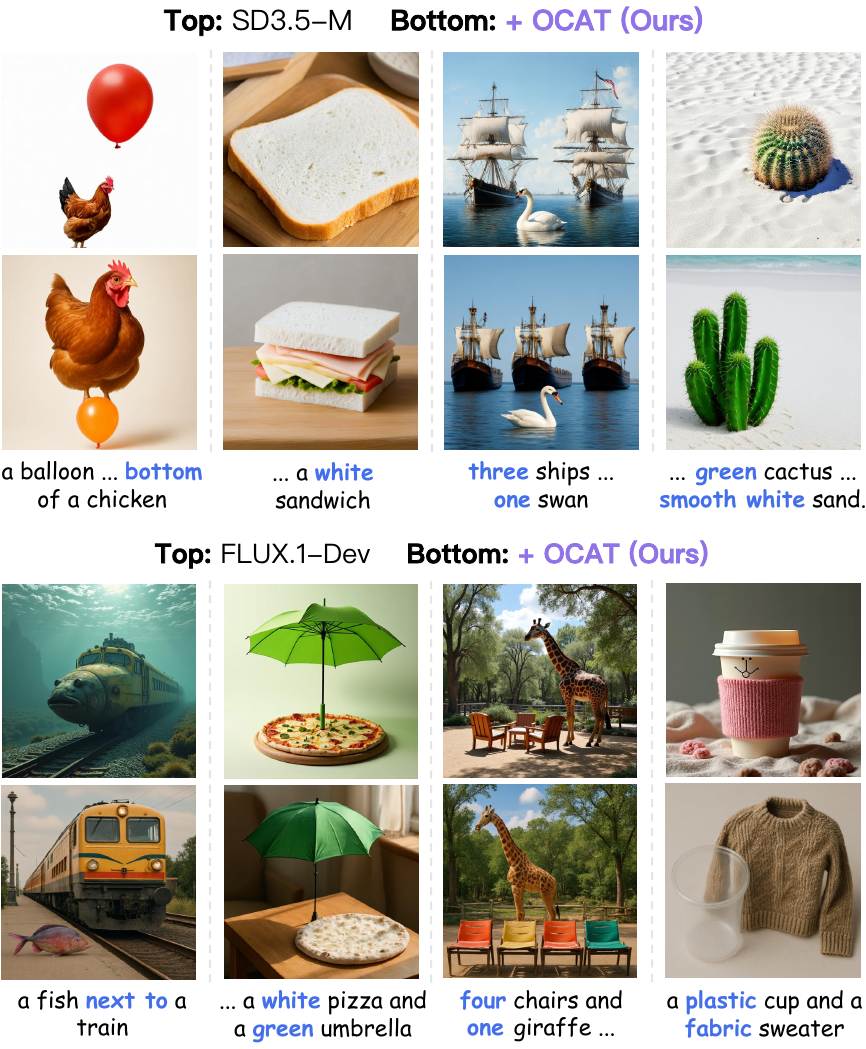}
\vspace{-16pt}
\caption{\textbf{Qualitative results.} OCAT mitigates compositional failures on both base models while preserving generation fidelity.}
\vspace{-12pt}
\label{fig:main-qualitative}
\end{figure}

\noindent\textbf{Evaluation protocol.}
We evaluate OCAT on two challenging compositional text-to-image benchmarks: GenEval~\cite{geneval} and T2I-CompBench++~\cite{t2icompbench++}, comparing against representative text-to-image models and strong compositional baselines.
GenEval covers six object-centric sub-tasks: single object, two objects, counting, color, spatial position, and attribute binding.
For comparability with prior work, we evaluate T2I-CompBench++ across seven established categories: color, shape, texture, 2D and 3D spatial relationships, non-spatial interactions, and numeracy.
Following official protocols, we report per-category scores alongside the overall score for GenEval, and define \emph{Average} on T2I-CompBench++ as the unweighted mean across the seven reported categories for each model.

\noindent\textbf{Implementation details.}
We evaluate OCAT on two representative rectified-flow backbones of different parameter scales: Stable Diffusion 3.5 Medium (SD3.5-M)~\cite{sd3} and FLUX.1-Dev~\cite{flux1-dev}.
Using full-parameter fine-tuning, we first warm up each model under the standard flow-matching objective on a diverse 1:1 aspect-ratio subset of Echo-4o-Image~\cite{echo4o} with native resolutions exceeding $512 \times 512$.
We subsequently conduct counterfactual training on OCAT-Instruct-24K with $\lambda = 1$ and $\tau = 0.01$, using the same Echo-4o-Image subset for regularization with $\beta = 0.1$.
Our models are fine-tuned at $512 \times 512$, with both adapted and corresponding base checkpoints evaluated under identical settings. 
We detail our training and evaluation setup, as well as baseline configurations in Appendix~\ref{app:exp}.

\begin{figure*}[t]
\centering
\includegraphics[width=\linewidth]{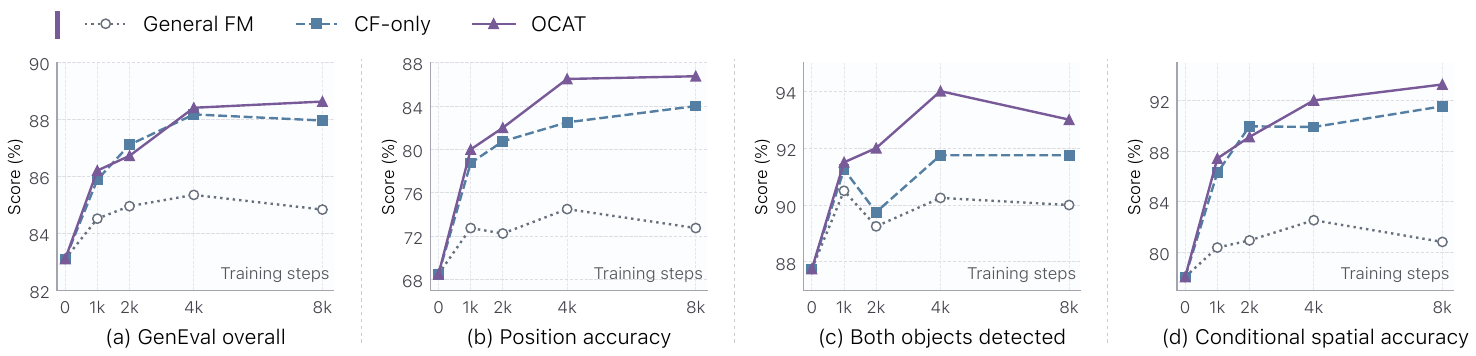}
\vspace{-16pt}
\caption{\textbf{Training dynamics on GenEval.}
From a shared warm-up checkpoint, we track \emph{General FM}, \emph{CF-only} (without general-domain regularization), and \emph{OCAT} across Overall, Position, and its decomposition into object detection rate and conditional spatial accuracy.}
\vspace{-10pt}
\label{fig:dynamics}
\end{figure*}

\subsection{Main Results}

\noindent\textbf{Quantitative results.}
Table~\ref{tab:geneval} and Table~\ref{tab:compbench} report the performance of our full OCAT recipe, while \S\ref{sec:ablation} isolates initialization and component contributions.
Across both benchmarks, OCAT yields consistent gains over the base SD3.5-M and FLUX.1-Dev checkpoints.
On GenEval, SD3.5-M improves overall score from 0.68 to 0.89, with position reaching 0.87.
The same pattern holds for the 12B-scale FLUX.1-Dev, whose overall score rises to 0.87 and position increases to 0.84.
Both adapted models outperform two strong compositional baselines in overall score: the reasoning-based T2I-R1~\cite{t2i-r1} and FocusDiff-7B~\cite{focusdiff}, which shares OCAT's use of paired supervision.
Evaluations on T2I-CompBench++ further confirm this trend, with average scores increasing from 0.5239 to 0.5946 on SD3.5-M and from 0.4853 to 0.5728 on FLUX.1-Dev. Both adapted models exceed the averages of 0.5448 for T2I-R1 and 0.5576 for FocusDiff-7B.
Notably, non-target capabilities such as single-object accuracy, shape, and texture are preserved or improved on both backbones, suggesting that the adaptation incurs no obvious compromise to un-intervened dimensions.
Collectively, these results demonstrate that the overall OCAT pipeline effectively mitigates compositional bottlenecks across backbones and scales.

\noindent\textbf{Qualitative results.}
Figure~\ref{fig:main-qualitative} compares generations from base models and their OCAT-adapted counterparts.
While pretrained baselines exhibit compositional failures such as relational reversal, attribute misbindings, and inaccurate counts, OCAT faithfully grounds the intended compositional factors without noticeable visual degradation.
More qualitative examples are provided in Appendix~\ref{app:qualitative}.

\subsection{Ablation Study}
\label{sec:ablation}

\noindent\textbf{Training recipes and initialization.}
To evaluate the effects of initialization and training recipes, we compare the SD3.5-M base and general warm-up checkpoint under matched steps from each initialization and aligned per-domain sample exposures in Table~\ref{tab:ablation}(a).
In both regimes, continued general training and independent counterfactual flow matching (\emph{CF FM}) yield small improvements, whereas the full OCAT recipe delivers the largest gains, reaching 0.81 overall from the base and 0.89 from warm-up (with FLUX.1-Dev showing the same progression in Appendix~\ref{app:exp}).
These results show that the full OCAT recipe consistently outperforms standard FM training on either data source and mitigates general-data scaling saturation, while general warm-up provides a stronger starting point.

\noindent\textbf{Training objective and gradient isolation.}
To isolate the contribution of each counterfactual loss term, we ablate objective variants under identical counterfactual-plus-general data mixtures in Table~\ref{tab:ablation}(b).
Flow matching regression alone (\emph{Flat FM}) reaches 0.86 overall but is bottlenecked on position at 0.79, showing that mixing counterfactual data without structured supervision is insufficient.
Removing flow matching regression (\emph{AS Only}) improves position at the cost of color binding, while naive joint optimization (\emph{FM + AS}) reaches 0.87 overall yet suppresses attribute binding to 0.74.
Detaching $E_{\mathrm{m}}$ in the ranking term via stop-gradient (\emph{FM + SG-AS}) avoids this gradient reweighting, lifting overall performance to 0.89.
These results indicate that \emph{assignment ranking and matched flow regression are complementary}: regression anchors generation while ranking enforces relational discrimination.
Appendix~\ref{app:exp} further compares our group-level assignment ranking with per-image ranking.

\noindent\textbf{Benefits of shared scene context.}
A central premise of OCAT is that isolating single-factor interventions benefits from an invariant scene context.
Table~\ref{tab:ablation}(c) tests this with two variants under matched training budgets: 
(i)~\emph{Recombined}, which randomly pairs samples across groups, and (ii)~\emph{Mixed-context}, which varies scene contexts (detailed in Appendix~\ref{app:exp}) within groups while preserving target factor edits.
Compared to {Shared-context} at 0.87 on position and 0.89 overall, {Recombined} drops position to 0.81, suggesting that arbitrary pairing fails to recover the gains of controlled counterfactual supervision.
{Mixed-context} also degrades position to 0.83 and overall to 0.86 despite preserving target edits.
Together, these results support the value of {controlled counterfactual grouping over arbitrary pairing}, with \emph{scene-context invariance providing further benefit}.

\noindent\textbf{Training dynamics and general-domain regularization.}
Figure~\ref{fig:dynamics} tracks three trajectories from the shared warm-up checkpoint: \emph{General FM}, \emph{CF-only} (OCAT without general regularization), and \emph{OCAT}.
Since standard position accuracy conflates object rendering with spatial layout, we decompose it into \emph{both-object detection rate} and \emph{conditional spatial accuracy}.
While \emph{General FM} yields only modest gains, both counterfactual variants substantially improve conditional spatial accuracy.
{CF-only} suffers an early dip in object detection and saturates earlier on the overall score, whereas {OCAT} preserves object recall and reaches higher performance across all metrics at 8k steps.
Appendix~\ref{app:exp} shows that \emph{OCAT} achieves a mean HPSv3~\cite{hpsv3} reward of 9.03 on GenEval prompts, compared with 8.73 for \emph{CF-only} and 8.86 for the warm-up checkpoint, and further examines sensitivity to the regularization weight $\beta$ and the number of general-domain samples.
Together, sustained object recall and higher preference scores suggest that \emph{general-domain regularization helps preserve generation fidelity}.

\section{Conclusion}

We propose \textbf{OCAT}, a framework demonstrating that compositional text-to-image generation can be effectively improved by learning from single-factor counterfactual interventions under invariant scene contexts.
By combining programmatic 3D simulation with structured assignment supervision, OCAT isolates targeted compositional factor shifts from visual confounders while preserving generation fidelity across flow matching backbones.
More broadly, our findings underscore the value of controlled counterfactual data curation for aligning visual generative models with explicit compositional constraints.
Limitations and future work are discussed in the supplementary material.

{
\small
\bibliographystyle{ieeenat_fullname}
\bibliography{main}
}

\clearpage
\appendix
\maketitlesupplementary
In this appendix, we describe data curation and the training algorithm in Sections~\ref{app:data} and~\ref{app:training}, respectively. Then, we provide training and evaluation settings, baseline configurations, and supplementary experiments in Section~\ref{app:exp}, while we also discuss limitations and future work in Section~\ref{app:limitations}.
Finally, Section~\ref{app:qualitative} presents additional qualitative examples to illustrate the effectiveness of our proposed approach.

\section{Additional Data Curation Details}
\label{app:data}
\subsection{Asset Sources and Licensing}
\label{app:asset-sources}

The repositories in Table~\ref{tab:asset-sources} supply 3D models, PBR materials, and environment assets, complemented by locally constructed geometry and procedurally assembled scenes. Available category and attribute annotations are retained, and missing semantic tags are supplemented using the procedure described in the main paper.

\subsection{Intervention Operator Design}
\label{app:intervention-operators}

\begin{figure*}[t]
\centering
\refstepcounter{suppprotocol}
\label{protocol:repair}
\begin{suppprotocol}{Protocol~\thesuppprotocol. Agent--host repair procedure}
\textbf{Inputs.} Initial baseline and variant renders, reported failures, available visual-review feedback, and permitted edits.
\par\medskip
\textbf{1. Agent: inspect and propose.}\par\smallskip
The agent queries scene parameters, measurements, and acceptance criteria through \texttt{inspect}, then proposes at most one joint candidate through \texttt{evaluate\_candidate}. Edits are restricted to the permitted scope and preserve asset identities, each member's prescribed intervention states, and group size. Shared updates apply identically and synchronously across both members; only authorized object-position updates may differ between members.
\par\medskip
\textbf{2. Host: apply and validate.}\par\smallskip
The host checks edit permissions and geometric feasibility before rendering. For passing candidates, it renders both members in Blender and evaluates them using the original validation criteria.
\par\medskip
\textbf{3. Agent: inspect and select.}\par\smallskip
Whenever a candidate is rendered, the agent reviews both images and validation results. It uses \texttt{finish} to select a valid candidate or end the attempt with the initial group.
\par\medskip
\textbf{4. Host: accept or discard.}\par\smallskip
The host exports only groups whose two members pass all original checks. Returning the initial group does not waive these requirements, and unresolved failures are discarded.
\end{suppprotocol}
\vspace{-12pt}
\end{figure*}

\noindent Each operator specifies a target change and the constraints that must hold across the resulting pair. A group intervenes along exactly one compositional axis, although realizing that change may require coordinated edits to multiple objects. Asset identities are preserved, and parameter differences are restricted to the operator-defined edit scope. The background, support, camera, and lighting are shared across the pair. The six operators cover three spatial relations, color assignment, object count, and object size:

\noindent\textbf{1. Horizontal (left and right).}\\
\emph{Intervention:} Reposition objects to reverse their horizontal ordering in the camera image.\\
\emph{Constraints:} Enforce opposite orderings and minimum separation, while limiting each object's projected vertical drift across the two members.

\noindent\textbf{2. Vertical (above and below).}\\
\emph{Intervention:} Reposition objects to reverse their vertical ordering in the camera image.\\
\emph{Constraints:} Enforce opposite orderings and minimum separation, while limiting each object's projected horizontal drift across the two members.

\noindent\textbf{3. Depth (front and behind).}\\
\emph{Intervention:} Reposition objects to reverse their ordering along the camera's viewing direction.\\
\emph{Constraints:} Require separated mesh depth intervals, projected overlap, and visibility of both objects.

\noindent\textbf{4. Color (recoloring and binding).}\\
\emph{Intervention:} Change one designated object's material base color or swap the color assignments of two objects.\\
\emph{Constraints:} Verify the target color label and material state for each role, preserving geometry, layout, and the number of instances for every role.

\begin{table}[t]
\centering
\small
\setlength{\tabcolsep}{4pt}
\renewcommand{\arraystretch}{1.08}
\caption{\textbf{Asset sources and licenses.} License types may vary across assets within the same repository.}
\vspace{-4pt}
\label{tab:asset-sources}
\urlstyle{same}
\begin{tabularx}{\linewidth}{@{}l >{\raggedright\arraybackslash}X@{}}
\toprule
\textbf{Source} & \textbf{Link and license} \\
\midrule
Objaverse & Link: \url{https://objaverse.allenai.org/} \\
& License: CC BY 4.0; CC0; CC BY-NC 4.0 \\
\addlinespace[3pt]
BlenderKit & Link: \url{https://www.blenderkit.com/} \\
& License: Royalty Free; CC0 \\
\addlinespace[3pt]
Poly Haven & Link: \url{https://polyhaven.com/} \\
& License: CC0 \\
\addlinespace[3pt]
Poly Pizza & Link: \url{https://poly.pizza/} \\
& License: CC BY; CC0 \\
\addlinespace[3pt]
ambientCG & Link: \url{https://ambientcg.com/} \\
& License: CC0 \\
\bottomrule
\end{tabularx}
\vspace{-8pt}
\end{table}

\noindent\textbf{5. Count (instance quantity).}\\
\emph{Intervention:} Enable or disable predefined instance slots to change the quantity of one designated role in scenes with one or multiple object categories.\\
\emph{Constraints:} Verify active counts and visibility, keep other roles' counts fixed, and preserve the assets, transforms, and appearance assigned to all predefined slots.

\noindent\textbf{6. Size (scale, height, and length).}\\
\emph{Intervention:} Apply uniform scaling or scaling along an eligible semantic axis to vary model scale, height, or length, including exchanges of two objects' size states within the same size family.\\
\emph{Constraints:} Use assets supporting the requested variation, verify permitted scaling endpoints, and keep horizontal scene coordinates fixed while adjusting vertical position as needed to maintain contact with the support.

All operators also enforce framing, visibility, support contact, and non-penetration for both members. Groups that fail these checks are handled by the agent-guided repair procedure described in \S\ref{app:agent-repair}.

\subsection{Agent-Guided Repair}
\label{app:agent-repair}

Agent-guided repair attempts to recover groups that fail initial validation while preserving the prescribed counterfactual intervention. The agent first examines both initial renders alongside scene parameters, measurements, and validation feedback. Measurements and validation feedback locate constraint violations, while the paired images help assess framing, object visibility, and the clarity of the intended relation. Together, this evidence guides a joint correction within the permitted edit scope.

\noindent\textbf{Execution and validation.}
We implement this agent using Codex with GPT-6 Astra Medium. To execute its proposals, a programmatic scene controller, referred to as the \emph{host}, maintains the scene state, applies updates in Blender~\cite{blender}, and runs validation. As summarized in Protocol~\ref{protocol:repair}, at most one \emph{joint candidate} is evaluated per group. Any changes to shared parameters apply identically to both members, while member-specific adjustments remain within the permitted scope and preserve the prescribed intervention states. The host checks edit permissions and geometric feasibility before rendering. If these checks pass, it renders both members and returns their images and validation results for the agent to inspect. Both members must pass all original checks for acceptance; otherwise, the group is discarded.

\begin{figure}[t]
    \centering
    \includegraphics[width=\linewidth]{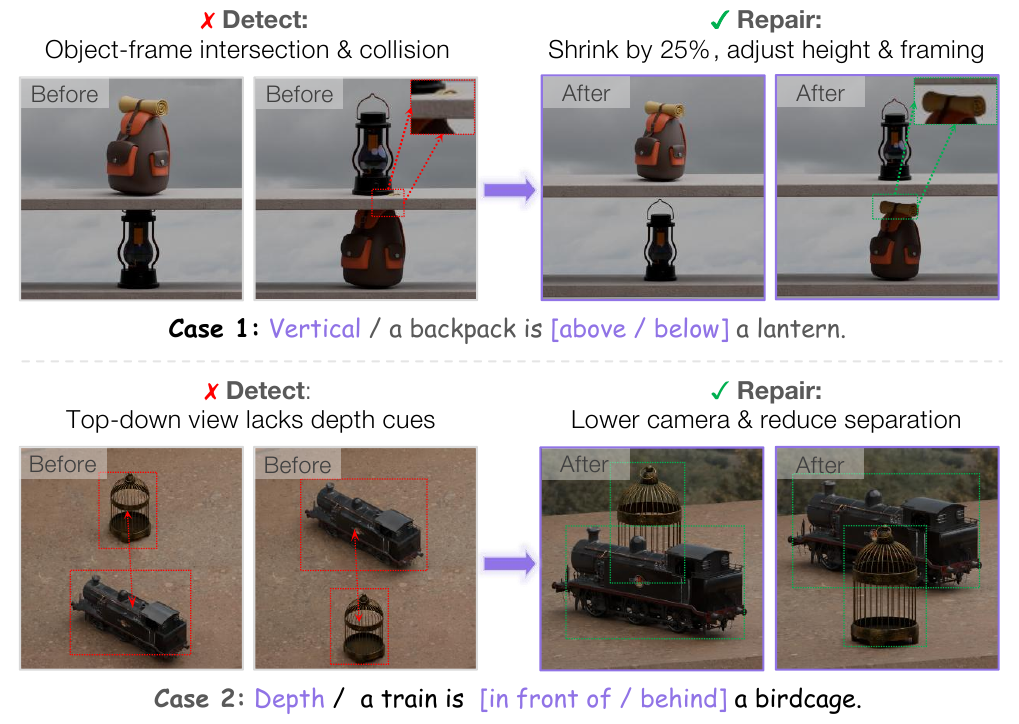}
    \vspace{-16pt}
    \caption{\textbf{Agent-guided repair examples.} Vertical and depth pairs before and after repair, illustrating adjustments to framing, relative object placement, and depth cues.}
    \vspace{-8pt}
    \phantomsection
    \label{fig:repair-examples}
\end{figure}

\noindent\textbf{Repair examples.}
Figure~\ref{fig:repair-examples} shows two counterfactual groups before and after agent-guided repair. For the vertical backpack--lantern pair, the repair applies a shared 25\% reduction in object scale, adjusts vertical positions, and reframes the scene while preserving the above and below states. For the train--birdcage depth pair, it lowers the camera and reduces object separation to improve depth cues.

\subsection{Caption Construction}
\label{app:caption-construction}

We construct captions from structured scene metadata to describe each scene's objects and prescribed intervention state. Generation follows deterministic, task-specific templates with the shared prefix \emph{A 3D-rendered scene}. Within each template, object descriptions follow the prescribed role order and place counts or articles before annotated color, material, pattern, and category names. Unspecified attributes are omitted. In counting captions, explicit quantities replace articles, including when the count is \emph{one}.

We combine object descriptions according to the task: count and color captions list objects in a \emph{containing} clause, while spatial captions connect two object descriptions through the target relation in a \emph{with} clause. Size captions append descriptions of each object's prescribed model scale, height, or length state, such as \emph{small model scale}.

For a counterfactual group, both captions use the same template and object order, keeping non-target descriptions fixed. Only the targeted states and necessary grammatical agreement change between members. For example, a color-binding swap changes \emph{a \textbf{blue} coat and a \textbf{red} handsaw} to \emph{a \textbf{red} coat and a \textbf{blue} handsaw}.

\section{Additional Training Details}
\label{app:training}

After general-domain warm-up, OCAT jointly optimizes counterfactual assignment and general-domain regularization. Algorithm~\ref{alg:app-update} details one update: a global batch of $B_g$ counterfactual groups provides matched and swapped errors using noise and timesteps shared within each group. The matched error supplies regression supervision and serves as a detached reference only inside the ranking term. A separate global batch of $B_n$ general-domain image-text pairs supplies the flow matching regularizer; the two losses are combined before a single optimizer step.

\noindent\textbf{Gradient weighting.}
With stop-gradient, the per-group loss in Algorithm~\ref{alg:app-update} yields the following gradient:
\begin{equation}
\nabla_\theta \ell_g
=
\nabla_\theta E_{\rm m}
-
\lambda\,\sigma(d)\,\nabla_\theta E_{\rm s},
\end{equation}
where $\sigma$ denotes the sigmoid function.
Stop-gradient keeps the coefficient of the matched regression gradient at one; without detachment, this coefficient becomes $1+\lambda\sigma(d)$.
The swapped-error coefficient decreases in magnitude as the assignment gap $E_{\rm s}-E_{\rm m}$ grows.

\section{Additional Experimental Details}
\label{app:exp}

\subsection{Training and Evaluation Setup}
\label{app:setup}
\noindent\textbf{Training configurations.}
For general-domain supervision, we use the instruction-following subset of Echo-4o-Image~\cite{echo4o}, which provides diverse GPT-4o-generated image-text pairs~\cite{gpt4o}.
We first warm up both models for 5k steps under standard flow matching with a global batch size of 8 images.
The warm-up learning rates are $10^{-4}$ and $5\times10^{-6}$ for Stable Diffusion 3.5 Medium~\cite{sd35-medium} (SD3.5-M) and FLUX.1-Dev~\cite{flux1-dev}, respectively.
We conduct counterfactual training for 8k steps on both backbones, with learning rates of $2\times10^{-5}$ and $2.5\times10^{-6}$, respectively.
Each counterfactual training update uses a global batch of 4 counterfactual groups and 4 general-domain images from the same Echo-4o-Image subset.
Within each stage, we use a constant learning rate and train both backbones with mixed precision on 4 NVIDIA H100 GPUs.

\begin{algorithm}[htbp]
\caption{One OCAT update after warm-up}
\label{alg:app-update}
\small
\begin{algorithmic}[1]
\Require Warmed-up model $v_\theta$; global batch sizes $B_g$ (groups), $B_n$ (pairs); weights $\lambda,\beta$; temperature $\tau>0$
\Statex $x_1$ denotes a clean image latent; $c$ its caption.
\State Sample $B_g$ counterfactual groups $\mathcal G$
\ForAll{$g=\{(x_1^{(i)},c_i)\}_{i=1}^2\in\mathcal G$}
  \State Sample shared $x_0\sim\mathcal N(0,\mathbf I)$ and $t\in[0,1]$
  \For{$i\in\{1,2\}$}
    \State $x_t^{(i)}\gets(1-t)x_0+t x_1^{(i)}$
    \For{$j\in\{1,2\}$}
      \State $e_{ij}\gets\|v_\theta(x_t^{(i)},t,c_j)-(x_1^{(i)}-x_0)\|_2^2$
    \EndFor
  \EndFor
  \State $E_{\rm m}\gets(e_{11}+e_{22})/2$, \quad $E_{\rm s}\gets(e_{12}+e_{21})/2$
  \State $d\gets(\operatorname{sg}(E_{\rm m})-E_{\rm s})/\tau$
  \State $\ell_g\gets E_{\rm m}+\lambda\tau\,\operatorname{softplus}(d)$
\EndFor
\State $\mathcal L_{\rm CF}\gets B_g^{-1}\sum_{g\in\mathcal G}\ell_g$
\State Sample $B_n$ general-domain pairs $\mathcal N$
\ForAll{$(x_1,c)\in\mathcal N$}
  \State Sample $x_0\sim\mathcal N(0,\mathbf I)$ and $t\in[0,1]$
  \State $x_t\gets(1-t)x_0+t x_1$
  \State $\ell_{\rm FM}(x_1,c)\gets\|v_\theta(x_t,t,c)-(x_1-x_0)\|_2^2$
\EndFor
\State $\mathcal L_{\rm FM}^{\rm gen}\gets B_n^{-1}\sum_{(x_1,c)\in\mathcal N}\ell_{\rm FM}(x_1,c)$
\State $\mathcal L_{\rm CA}\gets\mathcal L_{\rm CF}+\beta\mathcal L_{\rm FM}^{\rm gen}$
\State $\theta\gets\Call{OptimizerStep}{\theta,\nabla_\theta\mathcal L_{\rm CA}}$
\end{algorithmic}
\end{algorithm}

\noindent\textbf{Evaluation protocol.}
For SD3.5-M, FLUX.1-Dev, and their OCAT-adapted counterparts, we use a resolution of $512\times512$, 40 Euler sampling steps, and a noise schedule shift of 3.
SD3.5-M uses a CFG scale of 4.5, while FLUX.1-Dev uses an embedded guidance scale of 3.5.
Each adapted model shares inference settings with its base checkpoint, and both use the original benchmark prompts.

\noindent\textbf{Baseline configurations and score sources.}
We evaluate T2I-R1~\cite{t2i-r1} and Janus-FocusDiff-7B~\cite{focusdiff} (FocusDiff-7B) using publicly released checkpoints.
Both models generate images at $384\times384$ with a CFG scale of 5.0 and an image-token sampling temperature of 1.0, without top-$k$ or top-$p$ truncation for image-token sampling.
For each image, T2I-R1 independently samples a semantic chain of thought with top-$k=50$, a temperature of 1.0, and up to 512 new tokens, then appends it to the original prompt for image generation.
FocusDiff-7B uses the original prompt directly.
For the remaining baselines, published reports~\cite{t2icompbench++,infinity-beyond,promptreinjection,cogview4} provide the benchmark scores used in our comparisons.

\subsection{Counterfactual Supervision}
\label{app:counterfactual-supervision}

\noindent\textbf{Objective variants.}
Table~\ref{tab:ablation}(b) of the main paper compares four objectives from the same SD3.5-M warm-up checkpoint, with matched update counts and per-domain sample exposures.
\emph{Flat FM} applies standard flow matching to a mixture of counterfactual and general-domain image-text pairs.
On the CF stream, \emph{AS Only} uses the assignment penalty without matched FM or stop-gradient; \emph{FM + AS} adds $E_{\mathrm m}$, and \emph{FM + SG-AS} further detaches $E_{\mathrm m}$ only inside the penalty.
The assignment variants retain standard FM regularization on the general-domain stream.

\begin{table}[t]
\centering\small
\caption{\textbf{Ranking granularity on GenEval.} Overall and selected task scores are reported; the best values are in \textbf{bold}.}
\label{tab:app-ranking-granularity}
\setlength{\tabcolsep}{3pt}
\renewcommand{\arraystretch}{1.12}
\begin{tabularx}{\linewidth}{>{\raggedright\arraybackslash}Xcccc}
\toprule
\textbf{Ranking} & \textbf{Overall} & \textbf{Pos.} & \textbf{Count.} & \textbf{Color attr.} \\
\midrule
Per-image & 0.87 & 0.81 & 0.78 & \textbf{0.82} \\
\rowcolor[rgb]{0.93333,0.92549,0.94902} \textbf{Group-level (Ours)} & \textbf{0.89} & \textbf{0.87} & \textbf{0.82} & 0.79 \\
\bottomrule
\end{tabularx}
\end{table}

\begin{table}[t]
\centering\small
\caption{\textbf{Training stages on FLUX.1-Dev.} Checkpoints are evaluated with the same generation protocol.}
\label{tab:app-flux-stages}
\setlength{\tabcolsep}{3pt}
\renewcommand{\arraystretch}{1.12}
\begin{tabularx}{\linewidth}{>{\raggedright\arraybackslash}Xcccc}
\toprule
\textbf{Checkpoint} & \textbf{Overall} & \textbf{Pos.} & \textbf{Count.} & \textbf{Color attr.} \\
\midrule
Base & 0.66 & 0.20 & 0.73 & 0.46 \\
General FM warm-up & 0.82 & 0.65 & 0.81 & 0.65 \\
\rowcolor[rgb]{0.93333,0.92549,0.94902} \textbf{OCAT (Ours)} & \textbf{0.87} & \textbf{0.84} & \textbf{0.88} & \textbf{0.66} \\
\bottomrule
\end{tabularx}
\vspace{-4pt}
\end{table}

\noindent\textbf{Group-level versus per-image ranking.}
To assess the benefit of joint assignment supervision, we compare group-level assignment ranking with independent per-image ranking under otherwise identical training settings, changing only the order of aggregation and ranking.
Let $e_{ij}$ denote the velocity prediction error for image-caption pair $(i,j)$, and $E_{\mathrm m}=(e_{11}+e_{22})/2$.
The per-image CF objective is
\begin{equation}
\label{eq:app-per-image-ranking}
\begin{aligned}
\mathcal L_{\mathrm{image}}={}&E_{\mathrm m} \\
&+\frac{\lambda\tau}{2}\sum_{i=1}^{2}
\operatorname{softplus}\!\left(
\frac{\operatorname{sg}(e_{ii})-e_{i,3-i}}{\tau}
\right).
\end{aligned}
\end{equation}
Group-level ranking applies a common weight to the gradients of both swapped errors, while per-image ranking weights them separately according to the gap between each member's matched and swapped errors.
Table~\ref{tab:app-ranking-granularity} shows stronger overall compositional performance with group-level ranking, particularly in spatial relations and counting.
Per-image ranking scores higher on Color attribute, indicating a trade-off with overall compositional performance.

\noindent\textbf{Group construction.}
The controls in Table~\ref{tab:ablation}(c) of the main paper preserve dataset size, intervention-type proportions, initialization, and training budget.
\emph{Recombined} randomly regroups image-caption pairs across original groups.
\emph{Mixed-context} replays the OCAT-Instruct-24K metadata with altered backgrounds and support-surface appearance and mild camera and lighting perturbations within groups, preserving objects, intervention states, and caption semantics. Both members are revalidated using the same acceptance criteria as the original counterfactual groups.

\begin{table}[t]
\centering\small
\caption{\textbf{General-domain regularization on GenEval.}
All runs share the warm-up checkpoint, CF exposure, and update steps.
$k$ denotes the number of general-domain images used per group.}
\label{tab:app-nat-sensitivity}
\setlength{\tabcolsep}{3pt}
\renewcommand{\arraystretch}{1.12}
\begin{tabularx}{\linewidth}{>{\raggedright\arraybackslash}Xcccccc}
\toprule
\textbf{Setting} & $\boldsymbol{\beta}$ & $\boldsymbol{k}$ & \textbf{Overall} & \textbf{Pos.} & \textbf{Count.} & \textbf{Color attr.}\\
\midrule
CF-only & $0$ & $0$ & 0.88 & 0.84 & 0.79 & 0.78\\
Lower weight & 0.01 & 1 & 0.88 & 0.83 & 0.78 & \textbf{0.80}\\
Higher weight & 1 & 1 & 0.85 & 0.75 & 0.78 & 0.76\\
More~images & 0.1 & 4 & 0.88 & 0.85 & 0.80 & 0.78\\
\rowcolor[rgb]{0.93333,0.92549,0.94902} \textbf{OCAT (Ours)} & 0.1 & 1 & \textbf{0.89} & \textbf{0.87} & \textbf{0.82} & 0.79\\
\bottomrule
\end{tabularx}
\end{table}

\begin{table}[t]
\centering\small
\caption{\textbf{Preference-model evaluation on GenEval.} We use the HPSv3 reward model to score images from each checkpoint on the same GenEval set with four seeds per prompt. $\Delta$ denotes the difference in mean reward from the warm-up~checkpoint.}
\label{tab:app-nat-reward}
\setlength{\tabcolsep}{3pt}
\renewcommand{\arraystretch}{1.12}
\begin{tabularx}{\linewidth}{>{\raggedright\arraybackslash}Xcc}
\toprule
\textbf{Checkpoint} & \textbf{Mean reward}~$\uparrow$ & $\boldsymbol{\Delta}$\\
\midrule
General warm-up & 8.8556 & Ref.\\
CF-only & 8.7316 & $-0.1240$\\
\rowcolor[rgb]{0.93333,0.92549,0.94902} \textbf{OCAT (Ours)} & \textbf{9.0252} & $\boldsymbol{+0.1696}$\\
\bottomrule
\end{tabularx}
\vspace{-4pt}
\end{table}

\subsection{Training Stages and Regularization}
\label{app:stages-regularization}
We examine whether counterfactual training improves on general warm-up and how general-domain regularization affects compositional performance and generation fidelity.

\noindent\textbf{Training stages.}
Table~\ref{tab:app-flux-stages} traces compositional performance across successive FLUX.1-Dev checkpoints.
General warm-up provides substantial compositional gains, while subsequent counterfactual training yields further improvements, especially in spatial relations and counting.
Together with the SD3.5-M results in the main paper, this shows consistent gains across different backbones.

\noindent\textbf{Regularization weight and sample ratio.}
Table~\ref{tab:app-nat-sensitivity} examines the regularization weight $\beta$ and the number $k$ of general-domain images per CF group on SD3.5-M under otherwise matched counterfactual training.
The parameter $\beta$ scales the general-domain loss, while $k$ controls sample exposure.
With batch averaging, the coefficient of this loss remains $\beta$ as $k$ varies.
The default configuration achieves the highest Overall among the tested settings.

\noindent\textbf{Preference-model evaluation.}
Table~\ref{tab:app-nat-reward} complements compositional accuracy by evaluating SD3.5-M generations with HPSv3~\cite{hpsv3}, a reward model that scores image quality according to human preferences.
OCAT achieves higher scores than the warm-up checkpoint and CF-only baseline.
Together with the object-recall analysis in the main paper, these results support the role of general-domain regularization in preserving generation quality during adaptation.

\section{Limitations and Future Work}
\label{app:limitations}
\subsection{Limitations}
While OCAT effectively improves compositional text-to-image generation, two practical limitations remain in intervention coverage and training cost.
The current data curation pipeline covers a predefined set of single-factor interventions; extending its compositional coverage requires additional intervention operators and validation criteria.
Compared with flow matching on matched pairs alone, the training recipe adds swapped image-text predictions for assignment ranking and a parallel general-domain regularization loss, increasing computation per update.

\subsection{Future Work}
Future work could further explore the long-term value of controlled simulation data through advances in data construction and supervision design.
On the data side, more efficient curation and broader scene and intervention coverage could support diverse counterfactual data at greater scale.
On the supervision side, objectives that make fuller use of shared scene context and controlled factor changes could improve how text-to-image generative models learn and generalize from these data.

\section{Additional Qualitative Comparisons}
\label{app:qualitative}

\begin{figure*}[p]
    \centering
    \includegraphics[width=0.98\textwidth,height=0.93\textheight,keepaspectratio]{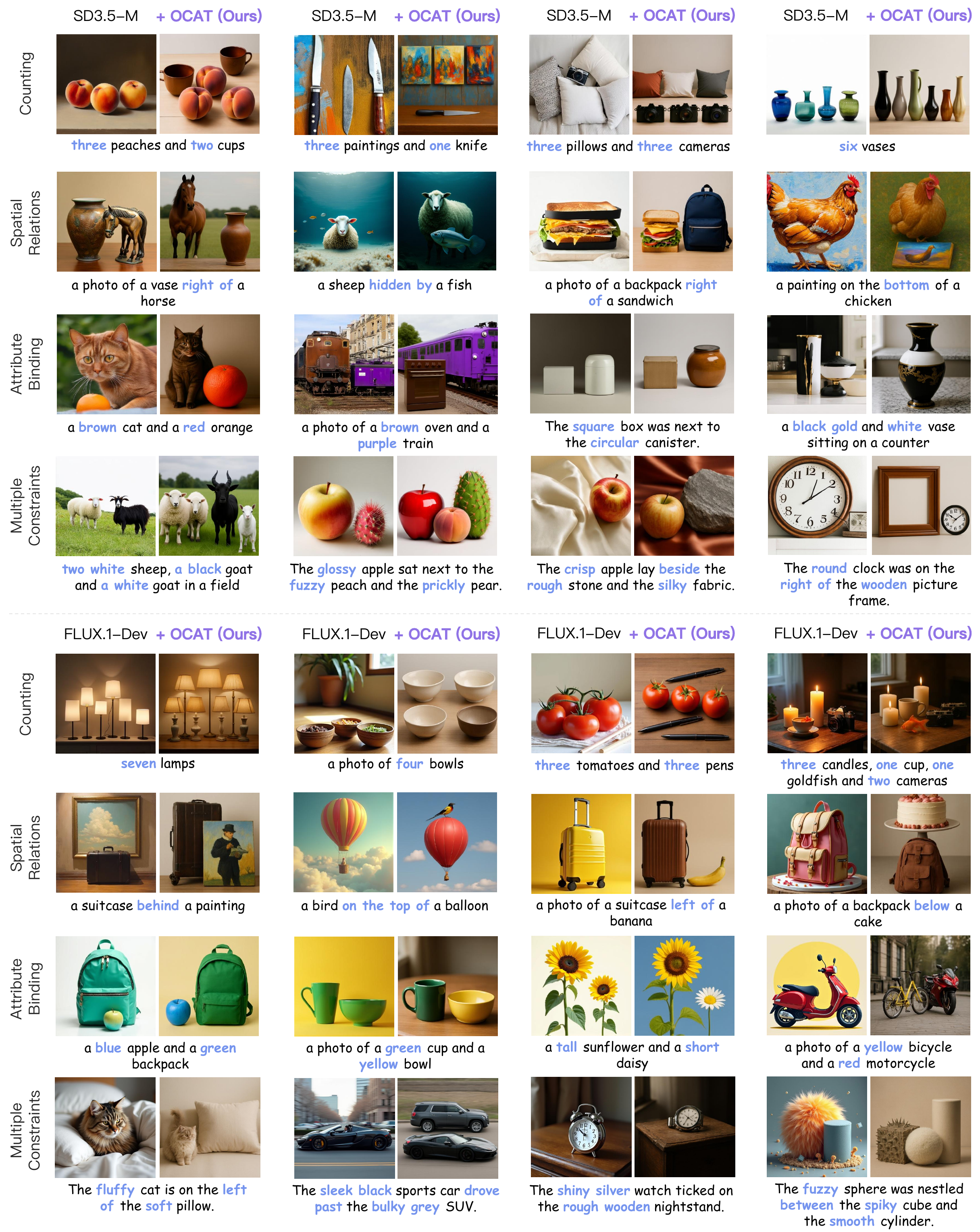}
    \caption{\textbf{Qualitative comparisons between base and OCAT-adapted SD3.5-M ({top}) and FLUX.1-Dev ({bottom}).}}
    \label{fig:supp_base_comparison}
\end{figure*}

\noindent\textbf{Comparisons with base models.}
Figure~\ref{fig:supp_base_comparison} illustrates improved compositional instruction following after OCAT adaptation on both SD3.5-M and FLUX.1-Dev.
The base models can produce recognizable objects and plausible scenes, but some requested relationships and properties remain unsatisfied.
The OCAT-adapted outputs follow the descriptions more closely across varied object combinations and scene contexts.
This improvement also extends to prompts that combine several compositional requirements.

\begin{figure*}[p]
    \centering
    \includegraphics[width=0.84\textwidth]{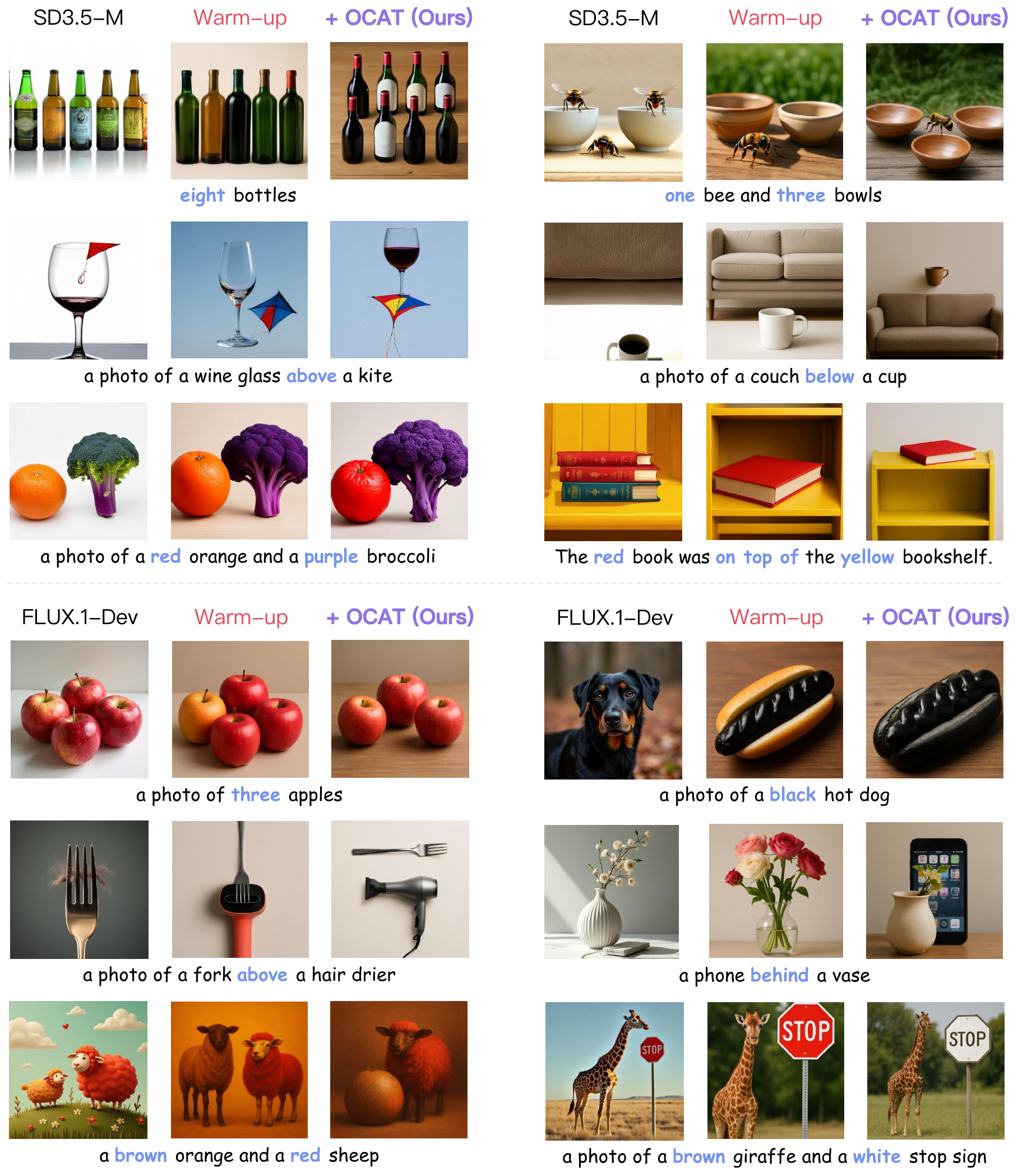}
    \caption{\textbf{Qualitative comparisons across training stages.} For SD3.5-M (top) and FLUX.1-Dev (bottom), each triplet shows base, general warm-up, and OCAT-adapted outputs from left to right for the same prompt.}
    \label{fig:supp_training_stages}
\end{figure*}

\noindent\textbf{Comparisons across training stages.}
Figure~\ref{fig:supp_training_stages} shows additional improvements in compositional instruction following after OCAT adaptation on both SD3.5-M and FLUX.1-Dev.
General warm-up can improve prompt interpretation and recover the main subject, but outputs may still omit other requested content or retain familiar appearances and layouts that conflict with the description.
The OCAT-adapted models more consistently include the requested elements and depict them according to the specified properties and relationships, including less typical combinations of object appearances and scene arrangements.
This progression is consistent with the quantitative training-stage results in the main paper and Table~\ref{tab:app-flux-stages}, which show further compositional gains after warm-up on both backbones.

\end{document}